\documentclass[11pt]{article}
\usepackage[preprint]{acl}
\usepackage{times}
\usepackage{latexsym}
\usepackage[T1]{fontenc}
\usepackage[utf8]{inputenc}
\usepackage{microtype}
\usepackage{inconsolata}
\usepackage{graphicx}
\usepackage{booktabs}
\usepackage{multirow}
\usepackage{amsmath,amssymb}
\usepackage{xcolor}
\usepackage{float}
\usepackage{needspace}
\input{tables/numbers} %
\input{tables/numbers_extra} %

\title{Coreference Signals in Pretrained Language Model Attention}

\author{Michal Podstawski \\ NASK National Research Institute, Warsaw, Poland \\ \texttt{michal.podstawski@nask.pl}}

\begin{document}
\maketitle

\begin{abstract}
Coreference can be read from frozen language models through pooled span representations or through attention between mentions.
We ask whether attention adds to span representations, in models with up to \nm{sizeMax} parameters.
We train mention-ranking probes on hidden states, on the pairwise attention features proposed in prior work (FREGE), and on both.
Combining the two gives the best OntoNotes scores with gold mentions in all \nm{ciN} models (\nm{nDec} decoders from \nm{nFam} families and \nm{nEnc} encoders); decoder gains over hidden states range from \nm{deltaMin} to \nm{deltaMax} CoNLL F1, with positive paired bootstrap intervals throughout.
The gain is pair-specific: shuffling attention features across mention pairs removes most of it, and enlarging the hidden-state probe does not close the gap.
Attention-only probes are the most accurate on WinoBias in most models (\nm{x/wino/Abest}/18) and, without target-domain calibration, on GAP (\nm{x/gap/Abest}/18); after threshold calibration on GAP they still outperform hidden-state probes (\nm{tr/gapcal/AgtH} models), though combined probes only in \nm{tr/gapcal/AgtHA}.
In \nm{abl/nWord} models, ablating the 16 heads ranked highest by the attention probe lowers a retrained hidden-state probe by \nm{abl/rtDropMin} to \nm{abl/rtDropMax} F1; the effect exceeds that of random heads from the same layers in two of them.
\end{abstract}

\section{Introduction}

Coreference resolution groups the mentions of a text that refer to the same entity.
Strong systems fine-tune encoders \citep{martinelli-etal-2024-maverick} or large decoders \citep{gan-etal-2025-low}.
A different approach keeps the pretrained backbone frozen and trains a lightweight probe on its internal representations, which raises the question of which representations are most useful for such a probe: pooled span states, pairwise attention features, or their combination.
A pooled span representation describes each mention in context, whereas attention between the tokens of two mentions is a direct feature of their interaction.
Since coreference is a relation between mentions, pairwise attention may expose information that is harder to recover from separately pooled spans.

Attention heads that track coreference have been found in BERT and GPT-2, mostly in analyses of individual heads, pronoun tasks or encoders \citep[][see \S\ref{sec:related}]{clark-etal-2019-bert,vig-2019-multiscale,tikhonov-ryabinin-2021-heads}.
What remains less clear is whether direct access to attention between mentions improves coreference resolution when contextual span representations are already available.
We address this question for document-level coreference in \nm{nDec} decoders and \nm{nEnc} encoders, with controls for probe capacity and layer access.
The pairwise attention features and the mention-ranking linker studied here were introduced in FREGE \citep{podstawski2026frege}, a document-level knowledge-graph extractor; rather than proposing an extraction architecture, this paper isolates their coreference signal with gold mentions and examines it across model families, domains and interventions.

Our findings are:
\begin{itemize}
  \item Combining attention with hidden states gives the best OntoNotes scores in all models. Most of the gain disappears when attention features are shuffled across pairs, a wider hidden-state probe does not reach the combined probe, and the gain shrinks but persists when both probes read the same layers (\S\ref{sec:results}).
  \item Attention-only probes are the most accurate on the pronoun benchmark WinoBias, a forced choice between two candidates, and on GAP without target-domain calibration. On GAP, a decision threshold calibrated in domain keeps them ahead of hidden-state probes but not of combined probes in most models.
  \item Ablating the 16 heads ranked highest by the attention probe lowers a retrained hidden-state probe in \nm{abl/nWord} models. The effect exceeds that of layer-matched random controls in two models, although in one of them the ablation also substantially increases the general language-modeling loss (\S\ref{sec:analysis}).
\end{itemize}

\section{Related Work}
\label{sec:related}

\paragraph{Coreference resolution.}
Span-based mention ranking \citep{lee-etal-2017-end} with fine-tuned encoders underlies strong systems: Maverick \citep{martinelli-etal-2024-maverick} reaches \nm{maverick/e2e} CoNLL F1 on OntoNotes.
Fine-tuned decoders reach high scores with constrained generation \citep{gan-etal-2025-low}, and coreference resolvers have also used frozen contextual embeddings \citep{kantor-globerson-2019-coreference}.
Resolvers trained on one corpus lose accuracy on others \citep{toshniwal-etal-2021-generalization}, which motivates our transfer evaluation.

\paragraph{Attention and probing for coreference.}
Attention-based pronoun resolution has been studied using individual heads and pooled multi-head features \citep{klein-nabi-2019-attention,yordanov-etal-2020-objective,tikhonov-ryabinin-2021-heads}, and BERT heads link mentions to their antecedents on OntoNotes \citep{clark-etal-2019-bert}.
Attention weights from selected BERT layers have also served as features for an SVM resolving conversational references \citep{kumar-callan-2019-step}.
In GPT-2, attention heads have been related to syntactic structure \citep{vig-belinkov-2019-analyzing}, and a visualization shows a head that attends from pronouns to candidate antecedents \citep{vig-2019-multiscale}.
Earlier work probes referential information in autoregressive language models \citep{sorodoc-etal-2020-probing}, edge probing includes coreference between given spans \citep{tenney2019what}, and recent experiments include coreference in modern model families \citep{li-subramani-2025-echoes-v4}.
Mechanistic work traces circuits for plural reference on synthetic data \citep{danh2026plural}.
Coreference has also been probed in attention value projections of QLoRA adapters \citep{shore-etal-2026-portnlp}; we instead study native attention weights and pooled states of untuned backbones.

\paragraph{Probing methodology.}
Probe performance depends on both the representation and what the probe itself can learn; control tasks \citep{hewitt-liang-2019-designing} and information-theoretic formulations \citep{pimentel-etal-2020-information,voita-titov-2020-information} address this distinction.
We follow this view and compare probe families under capacity and shuffling controls rather than reading absolute scores as information content.
Many attention heads can be removed with little loss \citep{michel2019sixteen}, so we test the contribution of specific heads with mean ablation \citep{wang2023interpretability} against random control heads.

\paragraph{Attention features as classifier inputs.}
Pooled attention features have been used for discourse classification in frozen decoders \citep{eichin-etal-2025-probing} and for relation classification in frozen BERT \citep{chizhikova-etal-2022-attention}.
Attention-based readouts have been compared with hidden-state classifiers for hallucination detection \citep{chuang-etal-2024-lookback}, and attention has been combined with hidden states for hallucination and answer-correctness detection \citep{volodichev-etal-2026-flash,liu-etal-2026-locating}.
Attention pooled over mention pairs and its combination with hidden states in a mention-ranking linker come from FREGE \citep{podstawski2026frege}, which builds document-level knowledge graphs from frozen decoder internals.

\section{Method}
\label{sec:method}

\paragraph{Input.}
A document is rendered as plain text (detokenized; speaker turns in OntoNotes are prefixed with the speaker name) and tokenized, and a sink token (BOS, or EOS if the tokenizer has no BOS) is prepended.
Mentions are word spans mapped to token spans.
For each mention $j$ we consider the $K{=}100$ preceding mentions as candidate antecedents, which covers \nm{kCov100}\% of nearest gold antecedents on OntoNotes dev.
Documents longer than the context window are processed in half-overlapping windows.
Each mention and its pairs are read in the earliest window that contains the mention; the hidden states of a mention always come from its own window.
A pair whose antecedent lies partly outside that window receives a flag feature, and its attention features are pooled over the antecedent tokens inside the window (zero if there are none).
All features of a window come from one forward pass with per-layer hooks that pool attention maps immediately, so no full attention tensor is stored.

\paragraph{Hidden-state features (H).}
From the residual stream after eight evenly spaced layers we take, for every mention, the mean over its tokens and its last token.
Features are standardized per layer, pooling type and dimension, combined by a learned scalar mix (one weight per layer, shared by both poolings) and layer-normalized.

\paragraph{Attention features (A).}
We use the pairwise attention features proposed in FREGE \citep{podstawski2026frege}.
Let $\alpha^{\ell,h}_{s,t}$ be the attention of query token $s$ to key token $t$ in layer $\ell$, head $h$.
For a pair (antecedent $i$, anaphor $j$) with token sets $T_i, T_j$ we compute, for every layer and head,
\begin{align*}
a^{\max}_{\ell h} &= \max_{s\in T_j}\max_{t\in T_i}\alpha^{\ell,h}_{s,t},\\
a^{\text{mean}}_{\ell h} &= \tfrac{1}{|T_j||T_i|}\textstyle\sum_{s\in T_j}\sum_{t\in T_i}\alpha^{\ell,h}_{s,t},\\
v^{\max}_{\ell h} &= \max_{s\in T_j}\max_{t\in T_i}\alpha^{\ell,h}_{s,t}\,\lVert W_O^{h} v^{h}_t\rVert,
\end{align*}
where $W_O^h v^h_t$ is the contribution of token $t$ through head $h$ to the residual stream \citep{kobayashi-etal-2020-attention}; for grouped-query attention, $v^h$ is the value of the key-value group of query head $h$.
For spans longer than 64 tokens, $T$ contains the first and last 32 tokens.
A model with $N_\ell$ layers and $N_h$ heads per layer gives $3N_\ell N_h$ features per pair (e.g., 1{,}008 for Qwen2.5-0.5B), which are log-transformed and standardized (Appendix~\ref{app:details}).
Because the anaphor follows its antecedent, these features are available in causal models without modification; for nested pairs, attention from an anaphor token to later antecedent tokens is zero under the causal mask, and nesting flags (below) mark such pairs.
We call all three statistics attention features, although $v^{\max}$ also uses the value and output projections.

\paragraph{Probes.}
We use mention ranking: for anaphor $j$, a score $s(i,j)$ is computed for each candidate $i$ and for a dummy antecedent with score 0, and training maximizes the marginal likelihood of gold antecedents.
All probes include a linear term over distance features (mention, token and sentence distance buckets, two nesting flags and the window flag), which the MLP probes also receive as inputs.
\begin{itemize}
  \item \textbf{H}: an MLP over $[u_i, u_j, u_i\odot u_j]$, with $u=Pg$, a 256-dimensional projection of the mixed span representation $g$.
  \item \textbf{A}: the attention features are projected to 256 dimensions through a nonlinear layer before the scoring MLP.
  \item \textbf{HA}: one MLP over the hidden-state and projected attention features; this is the coreference linker of FREGE.
\end{itemize}
All MLPs have one hidden layer of size 512 with GELU activation.
Linear variants (A$_\text{lin}$: a linear score on attention features; H$_\text{bil}$: a low-rank bilinear score; HA$_\text{lin}$: their sum) appear in the analyses.
Clusters are decoded greedily by linking every mention to its best-scoring antecedent if that score exceeds the dummy.

\paragraph{Controls.}
We train (i) HA and A probes whose attention feature vectors are permuted across the pairs of each minibatch, while labels, hidden-state and distance features stay with their pair; a new permutation is drawn at every forward pass, including evaluation; (ii) a wider H probe, H$_{2\times}$, with projection rank 512 and hidden size 1024 instead of 256 and 512, which has more trainable parameters than HA in all \nm{x/params/H2xGtHA} models (Appendix~\ref{app:params}); and (iii) a layer-matched variant in which H and A read the same eight layers or all layers.

\section{Experimental Setup}
\label{sec:setup}

\paragraph{Data.}
OntoNotes 5.0 / CoNLL-2012 English \citep{pradhan-etal-2012-conll} (2,802/343/348 documents) is the main benchmark.
For transfer we evaluate OntoNotes-trained probes on LitBank \citep{bamman-etal-2020-annotated} (split 0), PreCo \citep{chen-etal-2018-preco} (official dev as test), English GUM \citep{zeldes2017gum} from CorefUD~1.4 \citep{nedoluzhko-etal-2022-corefud,corefud14}, GAP \citep{webster-etal-2018-mind} and WinoBias \citep{zhao-etal-2018-gender}.
Probes are additionally trained in domain on LitBank, GUM and Polish PCC \citep{ogrodniczuk2015pcc} (CorefUD).
The public CorefUD release has no test sets, so we use the official dev sets as test and hold out 10\% of train for development.

\paragraph{Evaluation.}
We report the CoNLL F1 (average of MUC \citep{vilain-etal-1995-model}, B$^3$ \citep{bagga1998algorithms} and CEAF$_e$ \citep{luo-2005-coreference}) computed with \texttt{coval} \citep{moosavi-etal-2019-using}.
We verified that gold clusters score 100, that our pipeline reproduces the official scorer on the original OntoNotes files, and that it reproduces Maverick's published OntoNotes result.
Singletons are excluded for OntoNotes and CorefUD and included for LitBank, PreCo, GAP and WinoBias.
On GAP, each of the two names is linked to the pronoun when their pair score exceeds the dummy (0); the later of the two mentions is the anaphor, so a name after the pronoun is scored backward from it, and both, one or neither name can be linked.
We report the F1 over these pronoun--name decisions and the female/male F1 ratio.
On WinoBias (Type 1 and Type 2 test sets) a pronoun counts as resolved when its score with the correct occupation exceeds its score with the other occupation (forced choice), and we report the mean accuracy over the pro- and anti-stereotypical sets (gender-parity scores in Appendix~\ref{app:bias}).
All results use gold mentions and are the mean over three probe seeds; learning rate and epoch are selected on dev (Appendix~\ref{app:details}).
Control, layer-control and component probes reuse the learning rate selected for the corresponding main probe.
For OntoNotes we report paired bootstrap confidence intervals over documents (1,000 resamples, 95\% percentile intervals; Appendix~\ref{app:ci}).
Differences, shares and counts in the text and tables are computed from unrounded values.

\paragraph{Models.}
The main comparison covers \nm{nDec} decoder models from the \nm{famList} families \citep{allal2025smollm2,qwen25,qwen3,grattafiori2024llama3,gemma3,olmo2,biderman2023pythia} (\nm{sizeMin}--\nm{sizeMax} parameters) and \nm{nEnc} encoders \citep{liu2019roberta,he2023debertav3,warner2025modernbert} with the same probes (checkpoints and revisions in Appendix~\ref{app:ckpt}).
Decoders read documents in windows of 4,096 tokens (2,048 for Pythia, its context length) and encoders in windows of 512 tokens.
With 512-token windows, the nearest gold antecedent of \nm{x/win/encNearestMin}--\nm{x/win/encNearestMax}\% of OntoNotes test anaphors lies outside the anaphor's window (about \nm{x/win/encPairsMax}\% of all gold antecedent pairs within the $K$ candidates); with decoder windows, none does.

\paragraph{Baselines.}
(i) Maverick \citep{martinelli-etal-2024-maverick} with the official OntoNotes checkpoint, evaluated by us with gold mentions, and
(ii) a simple LoRA baseline: LoRA fine-tuning \citep{hu2022lora} ($r{=}16$ on the attention projections) of the same model with a jointly trained mention-ranking head of the H type.
Unlike the frozen probes, it reads the final layer only, which gives weaker coreference probes than intermediate layers (Figure~\ref{fig:layers}), and it truncates documents to 4,096 tokens instead of using windows.

\paragraph{Implementation.}
All experiments run on NVIDIA RTX 3090 GPUs (24GB); coreference feature extraction and probes use PyTorch 2.6.0 and Transformers 5.19.0 \citep{wolf-etal-2020-transformers} with eager attention.
We validated the feature extractor against attention maps and value projections computed without hooks (maximum relative error \nm{extractorMaxRelErr} for the attention features).
Numerical precision and further details are given in Appendix~\ref{app:details}.

\section{Results}
\label{sec:results}

\begin{table}[t]
\centering\small
\setlength{\tabcolsep}{3pt}
\begin{tabular}{lcccc}
\toprule
Model & H & A & HA & $\Delta$ \\
\midrule
SmolLM2-360M & 86.5$_{\pm0.0}$ & 85.1$_{\pm0.2}$ & \textbf{88.4}$_{\pm0.1}$ & +2.0 \\
Qwen2.5-0.5B & 86.1$_{\pm0.3}$ & 83.9$_{\pm0.5}$ & \textbf{87.8}$_{\pm0.2}$ & +1.7 \\
Qwen2.5-1.5B & 87.0$_{\pm0.3}$ & 84.3$_{\pm0.1}$ & \textbf{88.8}$_{\pm0.3}$ & +1.8 \\
Qwen2.5-3B & 86.8$_{\pm0.0}$ & 85.7$_{\pm0.1}$ & \textbf{88.7}$_{\pm0.1}$ & +1.8 \\
Qwen2.5-7B & 86.9$_{\pm0.1}$ & 86.1$_{\pm0.3}$ & \textbf{89.4}$_{\pm0.3}$ & +2.4 \\
Qwen3-0.6B & 86.8$_{\pm0.1}$ & 85.1$_{\pm0.2}$ & \textbf{88.3}$_{\pm0.2}$ & +1.5 \\
Qwen3-1.7B & 86.9$_{\pm0.3}$ & 85.9$_{\pm0.4}$ & \textbf{89.1}$_{\pm0.1}$ & +2.2 \\
Llama-3.2-1B & 87.0$_{\pm0.1}$ & 85.3$_{\pm0.2}$ & \textbf{88.8}$_{\pm0.1}$ & +1.8 \\
Llama-3.2-3B & 87.3$_{\pm0.1}$ & 86.6$_{\pm0.3}$ & \textbf{89.8}$_{\pm0.0}$ & +2.5 \\
Gemma-3-1B & 86.4$_{\pm0.2}$ & 82.4$_{\pm0.1}$ & \textbf{88.4}$_{\pm0.1}$ & +2.0 \\
OLMo-2-1B & 87.0$_{\pm0.1}$ & 84.6$_{\pm0.5}$ & \textbf{88.8}$_{\pm0.3}$ & +1.8 \\
Pythia-160M & 83.3$_{\pm0.2}$ & 78.9$_{\pm0.5}$ & \textbf{84.9}$_{\pm0.2}$ & +1.5 \\
Pythia-410M & 85.5$_{\pm0.1}$ & 83.5$_{\pm0.3}$ & \textbf{87.2}$_{\pm0.2}$ & +1.7 \\
Pythia-1B & 85.6$_{\pm0.1}$ & 82.8$_{\pm0.5}$ & \textbf{87.5}$_{\pm0.3}$ & +1.9 \\
Pythia-2.8B & 86.9$_{\pm0.3}$ & 86.3$_{\pm0.2}$ & \textbf{89.2}$_{\pm0.2}$ & +2.3 \\
\midrule
RoBERTa-large & 89.2$_{\pm0.1}$ & 86.7$_{\pm0.1}$ & \textbf{90.6}$_{\pm0.2}$ & +1.4 \\
DeBERTa-v3-large & 90.4$_{\pm0.0}$ & 88.4$_{\pm0.0}$ & \textbf{92.1}$_{\pm0.1}$ & +1.7 \\
ModernBERT-large & 85.0$_{\pm0.2}$ & 80.9$_{\pm0.1}$ & \textbf{86.2}$_{\pm0.2}$ & +1.2 \\
\bottomrule
\end{tabular}
\caption{OntoNotes test CoNLL F1 with gold mentions (mean$_{\pm\text{std}}$ over 3 probe seeds). H: hidden states, A: attention features, HA: both (MLP probes); $\Delta$ = HA $-$ H, computed from unrounded values. Encoders below the line.}
\label{tab:gold}
\end{table}

\paragraph{Main comparison.}
Table~\ref{tab:gold} reports OntoNotes test results with gold mentions.
HA is the best configuration for all \nm{nDec} decoders and \nm{encPhrase}.
For decoders it improves over H by \nm{deltaMin} to \nm{deltaMax} CoNLL F1, and the paired bootstrap confidence intervals of HA$-$H are positive for \nm{ciAllPos} \nm{ciN} models (lowest lower bound \nm{ciLoMin}; Appendix~\ref{app:ci}).
A alone is weaker than H in domain.
On Qwen2.5-0.5B and 1.5B, frozen HA probes score \nm{Qwen2.5-0.5B/HA} and \nm{Qwen2.5-1.5B/HA} F1, compared with \nm{Qwen2.5-0.5B/LoRA} and \nm{Qwen2.5-1.5B/LoRA} for the simple LoRA baseline, and Maverick reaches \nm{maverick/gold} with gold mentions (Appendix~\ref{app:baselines}).
None of these scores is an end-to-end result.

\begin{table}[t]
\centering\small
\setlength{\tabcolsep}{2.5pt}
\begin{tabular}{lcccccc}
\toprule
Model & H & H$_{2\times}$ & HA & HA$_{\text{shuf}}$ & A & A$_{\text{shuf}}$ \\
\midrule
SmolLM2-360M & 86.5 & 86.3 & 88.4 & 86.6 & 85.1 & 28.3 \\
Qwen2.5-0.5B & 86.1 & 86.0 & 87.8 & 86.1 & 83.9 & 33.5 \\
Qwen2.5-1.5B & 87.0 & 87.1 & 88.8 & 87.0 & 84.3 & 33.5 \\
Qwen2.5-3B & 86.8 & 86.7 & 88.7 & 86.7 & 85.7 & 35.0 \\
Qwen2.5-7B & 86.9 & 86.9 & 89.4 & 87.0 & 86.1 & 36.3 \\
Qwen3-0.6B & 86.8 & 86.9 & 88.3 & 86.9 & 85.1 & 33.4 \\
Qwen3-1.7B & 86.9 & 86.8 & 89.1 & 87.0 & 85.9 & 28.9 \\
Llama-3.2-1B & 87.0 & 86.7 & 88.8 & 86.2 & 85.3 & 32.4 \\
Llama-3.2-3B & 87.3 & 87.1 & 89.8 & 87.2 & 86.6 & 36.4 \\
Gemma-3-1B & 86.4 & 86.7 & 88.4 & 86.8 & 82.4 & 30.1 \\
OLMo-2-1B & 87.0 & 87.3 & 88.8 & 87.6 & 84.6 & 33.4 \\
Pythia-160M & 83.3 & 83.3 & 84.9 & 83.5 & 78.9 & 29.6 \\
Pythia-410M & 85.5 & 85.5 & 87.2 & 85.6 & 83.5 & 33.3 \\
Pythia-1B & 85.6 & 85.4 & 87.5 & 86.0 & 82.8 & 30.3 \\
Pythia-2.8B & 86.9 & 86.8 & 89.2 & 86.9 & 86.3 & 34.2 \\
RoBERTa-large & 89.2 & 89.1 & 90.6 & 89.3 & 86.7 & 30.0 \\
DeBERTa-v3-large & 90.4 & 90.2 & 92.1 & 90.4 & 88.4 & 30.4 \\
ModernBERT-large & 85.0 & 84.9 & 86.2 & 84.8 & 80.9 & 30.7 \\
\bottomrule
\end{tabular}
\caption{Capacity and shuffling controls (OntoNotes test, CoNLL F1, mean over 3 seeds). H$_{2\times}$: wider hidden-state probe; $_{\text{shuf}}$: attention features permuted across pairs (\S\ref{sec:method}).}
\label{tab:control}
\end{table}

\paragraph{Shuffled and wider controls.}
Most of the improvement is lost when attention features are shuffled across pairs (Table~\ref{tab:control}).
Shuffled HA retains a median of \nm{ctl/retainedMedian}\% of the HA$-$H gain, with the largest share for \nm{ctl/retainedMaxModel} (\nm{ctl/retainedMax}\%).
The share is negative where shuffled HA falls below H, as for Llama-3.2-1B (\nm{x/ctl/llama1bShufMinusH} F1), so the permuted features act as noise there.
Shuffled A falls to \nm{ctl/AshufMin}--\nm{ctl/AshufMax} F1.
The wider hidden-state probe does not match HA, although it has more trainable parameters in every model.
A replication of the shuffled control with a fixed permutation within each document, on RoBERTa-large and on Qwen3-4B (a model outside the main comparison), changes shuffled HA by at most \nm{x/shufrep/HAmax} F1 and shuffled A by up to \nm{x/shufrep/Amax} F1 (Appendix~\ref{app:shufrep}).

\begin{table*}[t]
\centering\small
\setlength{\tabcolsep}{3pt}
\begin{tabular}{lcccccccc}
\toprule
Model & H$_8$ & H$_{all}$ & A$_8$ & A$_{all}$ & HA$_8$ & HA$_{all}$ & $\Delta_8$ & $\Delta_{all}$ \\
\midrule
SmolLM2-360M & 86.6 & 86.7 & 82.6 & 85.3 & 88.1 & 88.2 & +1.5 & +1.5 \\
Qwen2.5-0.5B & 86.1 & 86.3 & 81.2 & 83.4 & 87.2 & 87.9 & +1.0 & +1.6 \\
Qwen2.5-1.5B & 87.1 & 87.4 & 82.5 & 84.3 & 88.3 & 89.1 & +1.2 & +1.7 \\
Qwen2.5-3B & 86.6 & 86.9 & 82.6 & 84.9 & 88.5 & 89.0 & +2.0 & +2.1 \\
Qwen2.5-7B & 86.9 & 86.8 & 84.0 & 86.3 & 88.9 & 89.4 & +2.0 & +2.6 \\
Qwen3-0.6B & 86.6 & 87.0 & 82.4 & 85.5 & 87.9 & 88.2 & +1.4 & +1.2 \\
Qwen3-1.7B & 87.0 & 87.0 & 83.6 & 86.2 & 88.9 & 89.1 & +1.9 & +2.1 \\
Llama-3.2-1B & 87.1 & 87.1 & 84.8 & 85.6 & 88.8 & 88.8 & +1.7 & +1.7 \\
Llama-3.2-3B & 87.2 & 87.5 & 85.1 & 86.3 & 89.4 & 90.1 & +2.2 & +2.6 \\
Gemma-3-1B & 86.4 & 87.1 & 75.1 & 81.7 & 87.8 & 88.6 & +1.4 & +1.5 \\
OLMo-2-1B & 87.1 & 87.2 & 82.6 & 84.4 & 88.8 & 88.9 & +1.7 & +1.7 \\
Pythia-160M & 83.6 & 83.6 & 77.8 & 78.6 & 84.7 & 85.0 & +1.1 & +1.4 \\
Pythia-410M & 85.4 & 85.7 & 80.3 & 84.0 & 86.6 & 87.0 & +1.3 & +1.3 \\
Pythia-1B & 85.7 & 85.7 & 81.4 & 82.8 & 87.1 & 87.7 & +1.5 & +1.9 \\
Pythia-2.8B & 87.1 & 87.1 & 83.5 & 86.3 & 88.6 & 89.1 & +1.5 & +2.0 \\
RoBERTa-large & 89.2 & 89.3 & 84.1 & 86.7 & 90.2 & 90.6 & +1.0 & +1.4 \\
DeBERTa-v3-large & 90.6 & 90.5 & 85.3 & 88.7 & 91.3 & 91.9 & +0.7 & +1.4 \\
ModernBERT-large & 85.1 & 85.0 & 77.6 & 80.9 & 85.3 & 85.8 & +0.2 & +0.8 \\
\bottomrule
\end{tabular}
\caption{Layer-matched control (OntoNotes test, CoNLL F1, mean over 3 seeds). Subscript 8: hidden states and attention features from the same eight layers; \textit{all}: from all layers. $\Delta$ = HA $-$ H with the same layer access, computed from unrounded values. Separate extraction and probe runs from Table~\ref{tab:gold}: H$_8$ and A$_{all}$ differ from its H and A by up to \nm{x/lc/runDiffH} and \nm{x/lc/runDiffA} F1.}
\label{tab:layercontrol}
\end{table*}

\paragraph{Layer access.}
The main H probe reads eight layers, while A uses all layers.
We therefore re-extract OntoNotes with hidden states from all layers and give H and A access to either the same eight layers or all layers (Table~\ref{tab:layercontrol}).
These are separate extraction and training runs: for the same configuration, A$_{all}$ differs from A in Table~\ref{tab:gold} by up to \nm{x/lc/runDiffA} F1, more than the seed standard deviation.
Using hidden states from all layers changes H by \nm{lc/dHMin} to \nm{lc/dHMax} F1.
With the same eight layers, HA$-$H is smaller than in Table~\ref{tab:gold} for \nm{x/lc/nSmaller} of \nm{lc/n} models (mean \nm{x/lc/meanD8} against \nm{x/lc/meanD}) and ranges from \nm{lc/d8Min} (ModernBERT-large) to \nm{lc/d8Max}; with all layers it ranges from \nm{lc/dallMin} to \nm{lc/dallMax}.
Part of the gain in Table~\ref{tab:gold} thus comes from the wider layer access of the attention features; with matched access the gain stays positive in every model, but for DeBERTa-v3-large (\nm{DeBERTa-v3-large/lc/d8}) and ModernBERT-large (\nm{ModernBERT-large/lc/d8}) it is within the differences between separate runs (up to \nm{x/lc/runDiffA} F1).

\begin{table}[t]
\centering\small
\setlength{\tabcolsep}{4pt}
\begin{tabular}{lcccc}
\toprule
Test set & A$-$H & \#A$>$H & HA$-$H & \#A$>$HA \\
\midrule
LitBank & +1.2 & 16/18 & +2.3 & 2/18 \\
PreCo & +1.7 & 16/18 & +3.0 & 4/18 \\
GUM & +1.5 & 15/18 & +3.2 & 2/18 \\
GAP (F1) & +5.7 & 18/18 & +1.6 & 18/18 \\
WinoBias (acc.) & +7.0 & 17/18 & +4.0 & 16/18 \\
\bottomrule
\end{tabular}
\caption{Transfer of OntoNotes-trained probes, summarized over models: mean difference to the hidden-state probe and number of models where the attention-only probe is better (full results in Appendix~\ref{app:transfer}).}
\label{tab:transfer}
\end{table}

\paragraph{Transfer.}
Table~\ref{tab:transfer} summarizes the transfer of OntoNotes-trained probes (full results in Appendix~\ref{app:transfer}).
Without target-domain calibration, the A probe outperforms H on GAP for \nm{tr/gap/AgtH} models, and in the forced choice of WinoBias for \nm{tr/wino/AgtH}; \nm{sent/winoExc}.
It also outperforms HA on GAP (\nm{tr/gap/AgtHA}; for Pythia-160M the two differ by only \nm{x/gap/pythia160AminusHA} F1) and on WinoBias (\nm{tr/wino/AgtHA}).
When the GAP decision threshold is calibrated on GAP dev, A remains better than H (\nm{tr/gapcal/AgtH} models) but better than HA only for \nm{tr/gapcal/AgtHA} (Appendix~\ref{app:gapcal}).
On GAP, part of the weaker uncalibrated transfer of probes with hidden-state features is therefore a shift of the score scale, whereas WinoBias, a forced choice between two candidates, does not depend on a threshold.
Attention-only probes also have a smaller pro--anti gap on WinoBias than hidden-state probes in \nm{x/wino/AgapLtH} of 18 models (Appendix~\ref{app:bias}).
Higher accuracy and a smaller gap are different properties, and we do not read the gap as a measure of bias in the underlying model.
On the full-document transfer benchmarks LitBank, PreCo and GUM, HA has the highest mean score across models.

\begin{table*}[t]
\centering\small
\setlength{\tabcolsep}{4pt}
\begin{tabular}{lccccccccc}
\toprule
Model & \multicolumn{3}{c}{LitBank} & \multicolumn{3}{c}{PCC (Polish)} & \multicolumn{3}{c}{GUM} \\
 & H & HA & $\Delta$ & H & HA & $\Delta$ & H & HA & $\Delta$ \\
\midrule
SmolLM2-360M & 79.0 & 82.5 & +3.5 & 58.2 & 60.0 & +1.9 & 65.8 & 69.8 & +4.0 \\
Qwen2.5-0.5B & 78.3 & 82.2 & +3.9 & 62.3 & 64.4 & +2.0 & 66.5 & 69.6 & +3.1 \\
Qwen2.5-1.5B & 79.5 & 83.6 & +4.1 & 65.1 & 67.4 & +2.3 & 65.9 & 70.5 & +4.6 \\
Qwen2.5-3B & 80.4 & 84.2 & +3.8 & 61.5 & 64.3 & +2.8 & 65.3 & 71.1 & +5.8 \\
Qwen2.5-7B & 80.7 & 84.0 & +3.3 & 66.0 & 69.8 & +3.8 & 63.4 & 70.6 & +7.1 \\
Qwen3-0.6B & 80.0 & 82.7 & +2.8 & 64.3 & 67.2 & +2.9 & 67.2 & 71.0 & +3.8 \\
Qwen3-1.7B & 80.5 & 83.9 & +3.4 & 65.5 & 68.9 & +3.4 & 65.7 & 72.0 & +6.3 \\
Llama-3.2-1B & 80.5 & 83.4 & +3.0 & 65.5 & 68.1 & +2.7 & 66.8 & 71.5 & +4.7 \\
Llama-3.2-3B & 80.7 & 84.6 & +4.0 & 66.3 & 70.4 & +4.1 & 64.9 & 70.9 & +6.1 \\
Gemma-3-1B & 79.1 & 83.2 & +4.1 & 66.3 & 68.7 & +2.4 & 66.4 & 70.4 & +4.0 \\
OLMo-2-1B & 80.4 & 83.2 & +2.8 & 58.8 & 61.0 & +2.2 & 66.2 & 70.4 & +4.2 \\
Pythia-160M & 76.5 & 79.6 & +3.1 & 56.9 & 58.4 & +1.5 & 64.6 & 68.4 & +3.7 \\
Pythia-410M & 78.8 & 81.9 & +3.1 & 59.6 & 61.0 & +1.4 & 67.7 & 70.8 & +3.0 \\
Pythia-1B & 79.0 & 81.5 & +2.6 & 59.7 & 62.1 & +2.4 & 64.9 & 69.8 & +4.9 \\
Pythia-2.8B & 80.8 & 84.0 & +3.2 & 62.3 & 65.2 & +2.9 & 65.5 & 70.4 & +4.8 \\
RoBERTa-large & 80.9 & 83.5 & +2.6 & 58.7 & 59.9 & +1.1 & 70.6 & 72.7 & +2.2 \\
DeBERTa-v3-large & 82.8 & 86.4 & +3.7 & 70.8 & 72.7 & +2.0 & 70.3 & 74.3 & +3.9 \\
ModernBERT-large & 75.3 & 77.2 & +1.9 & 55.0 & 54.8 & -0.2 & 66.4 & 69.8 & +3.3 \\
\bottomrule
\end{tabular}
\caption{In-domain training on smaller datasets (CoNLL F1, gold mentions, mean over 3 seeds; $\Delta$ = HA $-$ H, computed from unrounded values).}
\label{tab:indomain}
\end{table*}

\begin{figure*}[t]
\centering
\includegraphics[width=\textwidth]{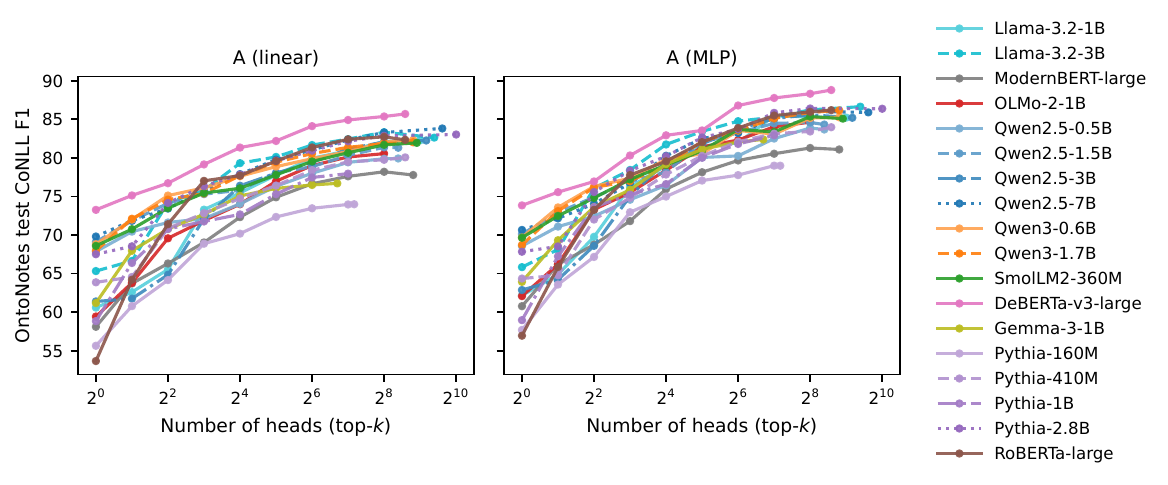}
\caption{OntoNotes test CoNLL F1 of attention probes restricted to the top-$k$ heads ranked on train/dev.}
\label{fig:topk}
\end{figure*}

\paragraph{In-domain training on LitBank, GUM and Polish PCC.}
Trained in domain on these smaller datasets (Table~\ref{tab:indomain}), HA$-$H ranges from \nm{in/litbank/min} to \nm{in/litbank/max} F1 on LitBank, \nm{in/gum/min} to \nm{in/gum/max} on GUM and \nm{in/pcc/min} to \nm{in/pcc/max} on PCC, where the only negative value comes from ModernBERT-large, an English encoder with local attention in most layers (\S\ref{sec:discussion}).
The gains on LitBank and GUM exceed those on OntoNotes \nm{sent/inVsOnto}.

\section{Reading Coreference from Heads and Layers}
\label{sec:analysis}

\begin{table*}[t]
\centering\small
\setlength{\tabcolsep}{4pt}
\begin{tabular}{llccccccc}
\toprule
Model & Heads & H & A & HA & NLL$_\text{pron}$ & NLL$_\text{other}$ & H$_\text{re}$ & HA$_\text{re}$ \\
\midrule
\multirow{4}{*}{SmolLM2-360M} & none & 86.5 & 85.1 & 88.4 & 2.03 & 2.80 & -- & -- \\
 & top-16 & 82.5 & 25.9 & 57.3 & 2.48 & 3.11 & 84.6 & 87.0 \\
 & random-16 & 86.4 & 84.5 & 88.1 & 2.07 & 2.85 & 86.4 & 88.0 \\
 & random-16 (layers) & 86.1 & 83.8 & 87.9 & 2.06 & 2.84 & 86.3 & 88.0 \\ \midrule
\multirow{4}{*}{Qwen2.5-1.5B} & none & 87.0 & 84.3 & 88.8 & 1.93 & 2.65 & -- & -- \\
 & top-16 & 84.6 & 13.9 & 70.4 & 2.87 & 2.77 & 85.5 & 87.8 \\
 & random-16 & 86.6 & 82.5 & 88.4 & 2.02 & 2.75 & 86.7 & 88.6 \\
 & random-16 (layers) & 84.5 & 81.3 & 86.7 & 2.39 & 3.14 & 85.5 & 87.5 \\ \midrule
\multirow{4}{*}{Qwen3-1.7B} & none & 86.9 & 85.9 & 89.1 & 1.92 & 2.69 & -- & -- \\
 & top-16 & 73.2 & 39.7 & 63.4 & 3.93 & 4.99 & 80.5 & 83.0 \\
 & random-16 & 86.6 & 85.2 & 88.7 & 1.97 & 2.75 & 86.7 & 89.0 \\
 & random-16 (layers) & 86.2 & 83.5 & 88.5 & 1.99 & 2.77 & 86.5 & 88.7 \\
\bottomrule
\end{tabular}
\caption{Mean-ablation of attention heads (OntoNotes test, gold mentions, CoNLL F1). H, A, HA: probes trained on the intact model and applied to features of the ablated model (attention features of ablated heads set to their mean). NLL: the model's negative log-likelihood on the first token of anaphoric pronouns and on all other tokens. H$_\text{re}$, HA$_\text{re}$: probes retrained on the ablated model (3 seeds). Top-16: heads ranked highest by the linear attention probe (train/dev); random-16: 16 heads outside the top 64 (mean of 3 draws; retraining: mean of 3 draws). Random-16 (layers): 16 heads outside the top 64 drawn from the same layers as the top 16.}
\label{tab:ablation}
\end{table*}

\paragraph{Top-$k$ heads.}
We rank heads by the group norm of their weights in the linear attention probe (trained on train, selected on dev) and retrain probes on the top-$k$ heads only (Figure~\ref{fig:topk}).
With 16 heads the MLP attention probe reaches \nm{x/top16/min}--\nm{x/top16/max} F1, \nm{x/top16/gapMin} to \nm{x/top16/gapMax} below the same probe on all heads in the same runs (\nm{x/topall/min}--\nm{x/topall/max}; separate runs from Table~\ref{tab:gold}), and performance grows roughly log-linearly in $k$.
This agrees with earlier findings that a small set of heads carries pronoun-resolution signal \citep{tikhonov-ryabinin-2021-heads}.
The ranking identifies heads whose features are predictive of coreference; the ablation below tests their contribution to hidden-state probes and pronoun prediction.

\paragraph{Ablating the top-ranked heads.}
We mean-ablate heads \citep{wang2023interpretability}: the input of the output projection for a head is replaced by its mean over 50 OntoNotes training documents.
The 16 heads ranked highest by the linear attention probe are compared with two controls in \nm{abl/n} models (Table~\ref{tab:ablation}), each drawn three times: 16 random heads outside the top 64, and 16 random heads outside the top 64 from the same layers as the top 16.
Probes trained on the intact model lose \nm{abl/frDropMin} to \nm{abl/frDropMax} F1 with hidden states when the top heads are ablated, and at most \nm{abl/frRandMax} with random heads outside the top 64 (mean over draws).
A frozen probe may fail only because its input distribution shifts, so we also retrain the H and HA probes on the ablated models.
Retrained H probes remain \nm{abl/rtDropMin} to \nm{abl/rtDropMax} F1 below the intact model after ablating the top heads, against at most \nm{abl/rtRandMax} F1 for random heads outside the top 64 (draw means; single draws up to \nm{x/abl/rand16SingleMax}, Appendix~\ref{app:abldraws}).
The effect of the layer-matched control differs across models.
In SmolLM2-360M and Qwen3-1.7B, ablating the top-ranked heads lowers the retrained probe substantially more than ablating random heads from the same layers.
In Qwen2.5-1.5B, whose top heads include early layers, layer-matched draws lower the retrained H probe as much as the top heads do (\nm{Qwen2.5-1.5B/abl/rt/randL16/H} F1 after layer-matched draws, \nm{Qwen2.5-1.5B/abl/rt/top16/H} after the top heads), but these draws also damage the model more broadly: the loss on non-pronoun tokens rises by \nm{Qwen2.5-1.5B/abl/randL16/nllODelta} nats, against \nm{Qwen2.5-1.5B/abl/top16/nllODelta} after ablating the top heads.
The ablation of the top heads also raises the model's loss on anaphoric pronouns, with different specificity.
For Qwen2.5-1.5B the increase is concentrated on pronouns (\nm{Qwen2.5-1.5B/abl/top16/nllPDelta} nats, against \nm{Qwen2.5-1.5B/abl/top16/nllODelta} on other tokens), and for SmolLM2-360M it is partly specific (\nm{SmolLM2-360M/abl/top16/nllPDelta} against \nm{SmolLM2-360M/abl/top16/nllODelta}).
For Qwen3-1.7B, ablating these heads raises the loss on all tokens (\nm{Qwen3-1.7B/abl/top16/nllPDelta} on pronouns, \nm{Qwen3-1.7B/abl/top16/nllODelta} on other tokens), so their role is not specific to coreference.
The larger drop of the attention-only probe is partly a direct consequence of the intervention, which sets the features of the ablated heads to their mean.

\begin{figure*}[t]
\centering
\includegraphics[width=\textwidth]{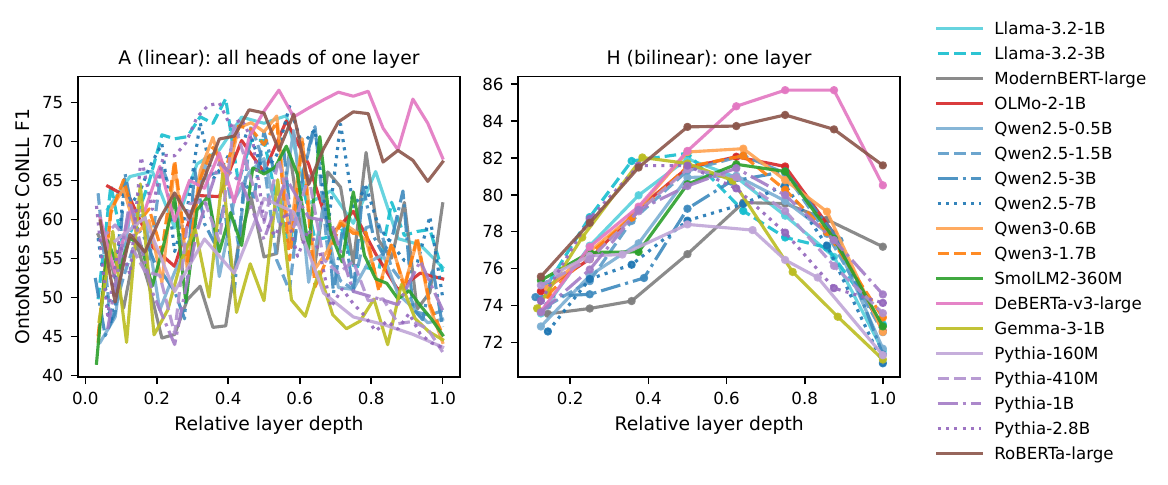}
\caption{Single-layer probes: attention features of all heads of one layer (left) and hidden states of one layer (right).}
\label{fig:layers}
\end{figure*}

\paragraph{Intermediate layers.}
Probes restricted to a single layer (Figure~\ref{fig:layers}) give the strongest results in intermediate layers for both attention and hidden states, and the final layers give weaker coreference probes.
The two panels use different probes and scales, so they compare depth profiles rather than absolute levels.

\paragraph{Feature components.}
Adding value-weighted attention to the max- and mean-pooled weights lowers the mean score of the A probe for \nm{comp/neg} of \nm{comp/n} models and \nm{sent/compPos}, with changes from \nm{x/vmax/min} to \nm{x/vmax/max} F1 and a mean of \nm{x/vmax/mean} (Appendix~\ref{app:components}).
Two of the three largest increases (Qwen2.5-3B and RoBERTa-large) occur where the probe on max- and mean-pooled weights is weaker than the probe on mean-pooled weights alone, so they may partly reflect variation in the component probes, which reuse the learning rate of the full A probe.
We keep the predefined three-statistic feature set for all models rather than selecting it after evaluation.

\section{Discussion}
\label{sec:discussion}

The controls of \S\ref{sec:results} tie the gain of the combined probe to the alignment of attention with mention pairs: it is not reproduced by shuffled attention features or by a wider hidden-state probe, and it persists, reduced, with matched layer access.
This fits the relational motivation of \S1: explicit interaction features are useful under the tested probing conditions, which does not mean that the residual stream lacks the corresponding information.

The two pronoun benchmarks separate two effects.
On WinoBias, a forced choice between two candidates, attention-only probes are more accurate without any decision threshold.
On GAP, where each name is accepted or rejected, calibration keeps them ahead of hidden-state probes but not of combined probes in most models, so their advantage over combined probes there depends on the threshold.

The larger gains on LitBank and GUM suggest that explicit mention-pair features may be most useful when little in-domain training data is available.
The datasets also differ in genre, annotation conventions and mention distributions, so our experiments do not isolate training-set size as the cause.

For encoders, windowed reading and local attention limit what attention features can see.
Besides the antecedents outside 512-token windows (\S\ref{sec:setup}), ModernBERT-large restricts attention to a 128-token window in 18 of its 28 layers.
This may contribute to its A probe being the weakest among the encoders and to its lack of a gain on Polish PCC, which it reads through an English tokenizer.

The ablations give model-dependent evidence.
Probe-ranked heads matter for the hidden-state probe more than random heads outside the top 64 in all three models, but more than random heads from the same layers only in SmolLM2-360M and Qwen3-1.7B, and in Qwen3-1.7B their removal raises the loss on all tokens.
Attributing these effects to coreference specifically requires more models and better-matched controls.

\section{Conclusion}
Across \nm{ciN} frozen language models, pairwise attention features add to pooled span representations in coreference probes with gold mentions; the gain depends on the alignment of attention features with mention pairs and is not reproduced by a wider hidden-state probe.
Attention-only probes are the most accurate on WinoBias and, without calibration, on GAP, and the probe-ranked heads matter for coreference probes in a model-dependent way.

\section*{Limitations}
Probe performance measures how accessible coreference information is to the tested probe architectures, not how much information the representations contain.
All comparisons use gold mentions, which removes mention-detection errors and, on OntoNotes (no singletons), restricts the candidates to mentions of annotated clusters; the results therefore measure antecedent linking and clustering rather than end-to-end coreference resolution.
They cover decoders from \nm{sizeMin} to \nm{sizeMax} parameters; we do not evaluate larger models.
The ablations cover \nm{abl/nWord} models with three draws per control and no control matched by the heads' effect on the language-modeling loss.
They do not identify a complete coreference mechanism or characterize all information in the residual stream.
Shuffling attention features also breaks their association with mention distance and other pair properties, so the control does not isolate coreference-specific information from these factors; it also redraws its permutation at every forward pass, including evaluation (Appendix~\ref{app:shufrep}).
Polish results exclude zero mentions (dropped subjects) and use exact span matching, so they are not comparable to CRAC shared-task scores.
All models see the same prompt-free rendering of the input, and speaker formatting may affect conversational genres.
OntoNotes is distributed by the LDC under a license; we use the CoNLL-2012 release for research only.

\paragraph{LLM Usage Statement.} This manuscript acknowledges the use of Claude Opus 5.5~\citep{opus55}, developed
by Anthropic, and of GPT-6.1 Sol~\citep{gpt61sol}, developed by OpenAI, to improve
language clarity, refine sentence structure, and enhance overall writing
precision. The study design, experiments, analysis, results, and conclusions remain
the sole responsibility of the author.

\bibliography{refs}

\appendix
\section{Implementation Details}
\label{app:details}

\paragraph{Training.}
Probes are trained with AdamW (weight decay $10^{-4}$) for up to 15 epochs with early stopping (patience 3) and 8 documents per batch; the learning rate ($10^{-3}$ or $3\cdot10^{-4}$) and the epoch are selected on dev, and every configuration is trained with seeds 0, 1 and 2.
Probes use a projection rank of 256, an MLP with one hidden layer of size 512 and GELU, dropout 0.2 and $K{=}100$ candidates; H mixes 8 evenly spaced layers.
The LoRA baseline uses $r{=}16$ on the query, key, value and output projections, learning rate $2\cdot10^{-4}$ ($10^{-3}$ for the scoring head), 4 epochs, gradient accumulation over 4 documents and documents truncated to 4,096 tokens.

\paragraph{Features.}
Attention features are transformed as $\log(x + 10^{-4})$ and standardized per feature with the mean and standard deviation of at most 200,000 training pairs; dev, test and transfer sets use the training statistics.
Hidden states are standardized per layer, pooling type and dimension with statistics from a training sample before the scalar mix, and the mixed vector of the mean-pooled and last-token states passes through a learned layer normalization.
Attention is computed with the eager implementation and its softmax in float32.
Encoders and Pythia run in float32 and the other decoders in bfloat16; for Pythia-160M, bfloat16 with eager attention raises the mean negative log-likelihood of \nm{pythiaNllDocs} OntoNotes dev documents from \nm{pythiaNllFp32} to \nm{pythiaNllBf16} nats per token.
The Maverick baseline runs in its own software environment.

\paragraph{Distance features.}
Mention distance (in mentions), token distance (in model tokens, divided by 8) and sentence distance are one-hot encoded in ten buckets with edges 1, 2, 3, 4, 5, 8, 16, 32 and 64; two binary flags mark an anaphor inside its antecedent and an antecedent inside its anaphor, and a third marks an antecedent outside the anaphor's window.

\paragraph{Head ranking and ablation.}
Heads are ranked by the L2 norm of the seed-averaged absolute weights of their three statistics in the linear attention probe (trained on train, epoch selected on dev); the test set is not used.
The mean used for ablation is taken over all token positions of the first 50 OntoNotes training documents (each cut to 2,000 tokens), separately for each layer and head.

\paragraph{Checkpoints.}
We use the main branch of each Hugging Face checkpoint, downloaded in October 2026. Revisions were not recorded at download time, so Appendix~\ref{app:ckpt} identifies them from the Hub commit history: none of the \nm{x/ckpt/n} repositories has a commit after \nm{x/ckpt/lastCommitMax}, so the listed main-branch revisions are the ones we downloaded.
For DeBERTa-v3-large, whose main branch holds PyTorch weights only, the library may load the safetensors conversion of the same weights (\texttt{refs/pr/13}); the two files hold identical tensors.

\onecolumn
\section{Further Results}
\label{app:tables}

\needspace{14\baselineskip}
\subsection{Bootstrap intervals}
\label{app:ci}
The paired bootstrap intervals of HA$-$H on OntoNotes are positive for all \nm{ciN} models, with the lowest lower bound at \nm{ciLoMin} F1 (Table~\ref{tab:ci}).

\begin{table}[H]
\centering\small
\begin{tabular}{lcc}
\toprule
Model & HA$-$H & 95\% CI \\
\midrule
SmolLM2-360M & +1.95 & [+1.62, +2.31] \\
Qwen2.5-0.5B & +1.74 & [+1.39, +2.13] \\
Qwen2.5-1.5B & +1.77 & [+1.38, +2.14] \\
Qwen2.5-3B & +1.84 & [+1.49, +2.19] \\
Qwen2.5-7B & +2.41 & [+2.06, +2.76] \\
Qwen3-0.6B & +1.49 & [+1.10, +1.84] \\
Qwen3-1.7B & +2.21 & [+1.83, +2.60] \\
Llama-3.2-1B & +1.79 & [+1.46, +2.14] \\
Llama-3.2-3B & +2.47 & [+2.06, +2.87] \\
Gemma-3-1B & +1.99 & [+1.63, +2.34] \\
OLMo-2-1B & +1.84 & [+1.47, +2.21] \\
Pythia-160M & +1.54 & [+1.17, +1.93] \\
Pythia-410M & +1.71 & [+1.35, +2.06] \\
Pythia-1B & +1.91 & [+1.51, +2.29] \\
Pythia-2.8B & +2.26 & [+1.87, +2.69] \\
RoBERTa-large & +1.42 & [+1.04, +1.81] \\
DeBERTa-v3-large & +1.66 & [+1.31, +2.04] \\
ModernBERT-large & +1.18 & [+0.81, +1.54] \\
\bottomrule
\end{tabular}
\caption{Paired bootstrap over the 348 OntoNotes test documents (1,000 resamples; the same resample for all seeds and both probes; per resample, the corpus CoNLL F1 of each seed, averaged over the 3 seeds; percentile intervals). The intervals reflect the sampling of test documents for the trained probes, not the variation from retraining them.}
\label{tab:ci}
\end{table}

\needspace{14\baselineskip}
\subsection{Baselines with gold mentions}
\label{app:baselines}
Frozen HA probes come within \nm{Qwen2.5-0.5B/LoRAgap} and \nm{Qwen2.5-1.5B/LoRAgap} F1 of a simple LoRA baseline on the same models, and Maverick, a fine-tuned resolver, reaches \nm{maverick/gold} with gold mentions (Table~\ref{tab:baselines}).

\begin{table}[H]
\centering\small
\begin{tabular}{llc}
\toprule
Model & System & CoNLL F1 \\
\midrule
Qwen2.5-0.5B & frozen HA & \nm{Qwen2.5-0.5B/HA} \\
 & simple LoRA & \nm{Qwen2.5-0.5B/LoRA} \\
Qwen2.5-1.5B & frozen HA & \nm{Qwen2.5-1.5B/HA} \\
 & simple LoRA & \nm{Qwen2.5-1.5B/LoRA} \\
Maverick & official checkpoint & \nm{maverick/gold} \\
\bottomrule
\end{tabular}
\caption{Baselines with gold mentions (OntoNotes test). The LoRA baseline reads the final layer only and truncates documents to 4,096 tokens (\S\ref{sec:setup}).}
\label{tab:baselines}
\end{table}

\needspace{14\baselineskip}
\subsection{Probe parameters}
\label{app:params}
The wider hidden-state probe H$_{2\times}$ has more trainable parameters than HA in all \nm{x/params/H2xGtHA} models, so the capacity control does not favour HA (Table~\ref{tab:params}).

\begin{table}[H]
\centering\small
\begin{tabular}{lcrcccc}
\toprule
Model & $d$ & layers$\times$heads & H & H$_{2\times}$ & A & HA \\
\midrule
SmolLM2-360M & 960 & 32$\times$15 & 0.91 & 2.60 & 0.52 & 1.41 \\
Qwen2.5-0.5B & 896 & 24$\times$14 & 0.87 & 2.53 & 0.41 & 1.26 \\
Qwen2.5-1.5B & 1536 & 28$\times$12 & 1.21 & 3.19 & 0.41 & 1.59 \\
Qwen2.5-3B & 2048 & 36$\times$16 & 1.47 & 3.72 & 0.59 & 2.04 \\
Qwen2.5-7B & 3584 & 28$\times$28 & 2.26 & 5.30 & 0.75 & 3.00 \\
Qwen3-0.6B & 1024 & 28$\times$16 & 0.94 & 2.66 & 0.49 & 1.42 \\
Qwen3-1.7B & 2048 & 28$\times$16 & 1.47 & 3.72 & 0.49 & 1.94 \\
Llama-3.2-1B & 2048 & 16$\times$32 & 1.47 & 3.72 & 0.54 & 1.99 \\
Llama-3.2-3B & 3072 & 28$\times$24 & 2.00 & 4.77 & 0.67 & 2.65 \\
Gemma-3-1B & 1152 & 26$\times$4 & 1.01 & 2.80 & 0.23 & 1.22 \\
OLMo-2-1B & 2048 & 16$\times$16 & 1.47 & 3.72 & 0.35 & 1.80 \\
Pythia-160M & 768 & 12$\times$12 & 0.81 & 2.40 & 0.26 & 1.05 \\
Pythia-410M & 1024 & 24$\times$16 & 0.94 & 2.66 & 0.45 & 1.37 \\
Pythia-1B & 2048 & 16$\times$8 & 1.47 & 3.72 & 0.25 & 1.70 \\
Pythia-2.8B & 2560 & 32$\times$32 & 1.73 & 4.24 & 0.94 & 2.65 \\
RoBERTa-large & 1024 & 24$\times$16 & 0.94 & 2.66 & 0.45 & 1.37 \\
DeBERTa-v3-large & 1024 & 24$\times$16 & 0.94 & 2.66 & 0.45 & 1.37 \\
ModernBERT-large & 1024 & 28$\times$16 & 0.94 & 2.66 & 0.49 & 1.42 \\
\bottomrule
\end{tabular}
\caption{Trainable parameters of the probes (millions), counted on the probe modules used in the experiments.}
\label{tab:params}
\end{table}

\needspace{14\baselineskip}
\subsection{Replication of the shuffled control}
\label{app:shufrep}
With a fixed permutation within each document, shuffled HA changes by at most \nm{x/shufrep/HAmax} F1 and shuffled A by up to \nm{x/shufrep/Amax} F1; in both models shuffling still removes nearly all of the gain of HA over H (Table~\ref{tab:shufrep}).

\begin{table}[H]
\centering\small
\begin{tabular}{lcccccccc}
\toprule
Model & \multicolumn{3}{c}{per-pass permutation} & \multicolumn{3}{c}{fixed permutation} & \multicolumn{2}{c}{A$_{\text{shuf}}$} \\
 & H & HA & HA$_{\text{shuf}}$ & H & HA & HA$_{\text{shuf}}$ & per-pass & fixed \\
\midrule
RoBERTa-large & 89.2 & 90.6 & 89.3 & 89.3 & 90.7 & 88.8 & 30.0 & 33.8 \\
Qwen3-4B & 87.3 & 89.7 & 87.5 & 87.4 & 89.5 & 87.6 & 39.7 & 38.4 \\
\bottomrule
\end{tabular}
\caption{Replication of the shuffled control (OntoNotes test, CoNLL F1, mean over 3 seeds). Per-pass permutation: the protocol of Table~\ref{tab:control}, a permutation across the pairs of a minibatch redrawn at every forward pass, also at evaluation. Fixed permutation: a permutation within each document, redrawn at every training step and fixed (seeded per document) at evaluation; all probes retrained. Qwen3-4B (Qwen/Qwen3-4B-Base) is not part of the main comparison; the two models were set for this replication before its results.}
\label{tab:shufrep}
\end{table}

\needspace{14\baselineskip}
\subsection{Transfer per model}
\label{app:transfer}
These are the per-model results behind Table~\ref{tab:transfer}: HA has the highest mean score on LitBank, PreCo and GUM, while A is the best probe on GAP (\nm{x/gap/Abest}/18) and on WinoBias in most models (\nm{x/wino/Abest}/18) (Table~\ref{tab:transfer-full}).

\begin{table}[H]
\centering\small
\setlength{\tabcolsep}{4pt}
\begin{tabular}{lccccccccccccccc}
\toprule
Model & \multicolumn{3}{c}{LitBank} & \multicolumn{3}{c}{PreCo} & \multicolumn{3}{c}{GUM} & \multicolumn{3}{c}{GAP (F1)} & \multicolumn{3}{c}{WinoBias (acc.)} \\
 & H & A & HA & H & A & HA & H & A & HA & H & A & HA & H & A & HA \\
\midrule
SmolLM2-360M & 77.0 & 78.5 & 79.7 & 76.1 & 79.1 & 78.5 & 60.5 & 62.1 & 63.1 & 67.4 & 74.0 & 72.6 & 62.2 & 68.7 & 66.3 \\
Qwen2.5-0.5B & 75.2 & 78.1 & 78.5 & 74.5 & 76.4 & 78.5 & 58.8 & 59.7 & 62.3 & 68.5 & 74.2 & 69.9 & 55.7 & 71.5 & 61.6 \\
Qwen2.5-1.5B & 77.8 & 77.6 & 80.3 & 76.3 & 76.6 & 78.7 & 60.1 & 60.4 & 63.6 & 69.6 & 78.9 & 72.1 & 64.0 & 69.8 & 65.4 \\
Qwen2.5-3B & 78.8 & 79.0 & 80.8 & 75.7 & 78.4 & 79.3 & 61.1 & 62.9 & 63.8 & 68.7 & 73.5 & 69.0 & 63.7 & 74.3 & 71.2 \\
Qwen2.5-7B & 78.5 & 78.7 & 81.6 & 76.5 & 77.1 & 79.0 & 60.2 & 62.1 & 63.9 & 71.7 & 79.0 & 75.2 & 66.4 & 73.3 & 69.9 \\
Qwen3-0.6B & 76.3 & 79.7 & 78.6 & 76.7 & 78.3 & 78.9 & 60.3 & 63.0 & 62.7 & 69.4 & 74.2 & 71.7 & 58.5 & 70.5 & 67.2 \\
Qwen3-1.7B & 78.0 & 78.7 & 80.9 & 75.8 & 79.5 & 80.8 & 59.7 & 63.0 & 64.0 & 70.1 & 76.3 & 72.3 & 66.5 & 71.6 & 70.2 \\
Llama-3.2-1B & 78.3 & 78.7 & 79.4 & 76.4 & 76.7 & 78.6 & 61.8 & 61.7 & 63.2 & 71.0 & 74.7 & 72.2 & 63.1 & 70.1 & 63.5 \\
Llama-3.2-3B & 78.2 & 81.2 & 81.9 & 75.4 & 77.4 & 79.5 & 60.8 & 63.2 & 64.8 & 73.6 & 79.9 & 74.8 & 60.8 & 70.6 & 67.4 \\
Gemma-3-1B & 74.3 & 76.3 & 76.8 & 73.7 & 74.2 & 77.9 & 58.2 & 58.0 & 61.5 & 70.1 & 75.5 & 72.2 & 60.1 & 70.5 & 65.9 \\
OLMo-2-1B & 77.8 & 78.4 & 79.1 & 74.3 & 76.7 & 75.4 & 60.8 & 62.2 & 63.0 & 69.3 & 74.5 & 70.6 & 68.2 & 56.8 & 62.1 \\
Pythia-160M & 72.0 & 73.4 & 74.6 & 73.8 & 72.9 & 76.0 & 57.1 & 55.9 & 59.7 & 64.6 & 65.8 & 65.8 & 49.7 & 54.9 & 57.4 \\
Pythia-410M & 74.7 & 76.3 & 77.9 & 73.7 & 77.2 & 78.3 & 57.9 & 60.6 & 62.5 & 68.6 & 74.2 & 69.4 & 60.5 & 68.6 & 64.2 \\
Pythia-1B & 76.6 & 76.8 & 77.7 & 75.2 & 76.3 & 78.0 & 59.1 & 60.5 & 62.8 & 68.1 & 74.0 & 68.5 & 54.9 & 65.0 & 55.6 \\
Pythia-2.8B & 78.8 & 79.7 & 81.9 & 75.3 & 77.5 & 79.7 & 60.5 & 62.4 & 64.4 & 74.0 & 77.8 & 73.1 & 64.1 & 71.3 & 69.1 \\
RoBERTa-large & 79.0 & 79.5 & 79.8 & 75.4 & 79.0 & 77.0 & 61.7 & 64.2 & 64.3 & 75.7 & 84.2 & 77.1 & 83.9 & 85.4 & 84.5 \\
DeBERTa-v3-large & 78.8 & 80.6 & 80.3 & 74.7 & 77.8 & 77.3 & 61.3 & 64.7 & 64.3 & 74.0 & 79.5 & 75.3 & 85.6 & 89.9 & 89.6 \\
ModernBERT-large & 73.0 & 72.7 & 74.5 & 74.3 & 73.5 & 76.5 & 58.9 & 59.1 & 62.4 & 67.3 & 73.0 & 69.1 & 63.1 & 75.3 & 71.2 \\
\bottomrule
\end{tabular}
\caption{Out-of-domain transfer of probes trained on OntoNotes (gold mentions; mean over 3 seeds). LitBank, PreCo, GUM: CoNLL F1; GAP: F1 over pronoun--name decisions; WinoBias: mean accuracy over pro- and anti-stereotypical test sets.}
\label{tab:transfer-full}
\end{table}

\needspace{14\baselineskip}
\subsection{GAP with a calibrated threshold}
\label{app:gapcal}
With a threshold calibrated on GAP dev, A stays above H in \nm{tr/gapcal/AgtH} models but above HA only in \nm{tr/gapcal/AgtHA} (Table~\ref{tab:gapcal}).

\begin{table}[H]
\centering\small
\begin{tabular}{lcccccc}
\toprule
Model & \multicolumn{3}{c}{standard decoding} & \multicolumn{3}{c}{calibrated threshold} \\
 & H & A & HA & H & A & HA \\
\midrule
SmolLM2-360M$^\dagger$ & 67.4 & 74.0 & 72.6 & 70.5 & 73.8 & 75.8 \\
Qwen2.5-0.5B & 68.5 & 74.2 & 69.9 & 71.5 & 74.4 & 74.5 \\
Qwen2.5-1.5B$^\dagger$ & 69.6 & 78.9 & 72.1 & 73.6 & 79.1 & 77.0 \\
Qwen2.5-3B & 68.7 & 73.5 & 69.0 & 72.2 & 75.0 & 75.2 \\
Qwen2.5-7B & 71.7 & 79.0 & 75.2 & 75.5 & 81.3 & 80.1 \\
Qwen3-0.6B & 69.4 & 74.2 & 71.7 & 73.1 & 76.4 & 75.3 \\
Qwen3-1.7B & 70.1 & 76.3 & 72.3 & 74.4 & 77.2 & 78.3 \\
Llama-3.2-1B & 71.0 & 74.7 & 72.2 & 73.9 & 77.7 & 75.8 \\
Llama-3.2-3B & 73.6 & 79.9 & 74.8 & 77.5 & 80.1 & 80.2 \\
Gemma-3-1B & 70.1 & 75.5 & 72.2 & 73.4 & 75.7 & 76.6 \\
OLMo-2-1B & 69.3 & 74.5 & 70.6 & 73.4 & 74.3 & 76.9 \\
Pythia-160M & 64.6 & 65.8 & 65.8 & 64.7 & 65.0 & 66.5 \\
Pythia-410M & 68.6 & 74.2 & 69.4 & 69.9 & 74.8 & 73.6 \\
Pythia-1B & 68.1 & 74.0 & 68.5 & 70.3 & 74.3 & 72.3 \\
Pythia-2.8B & 74.0 & 77.8 & 73.1 & 76.7 & 79.2 & 79.8 \\
RoBERTa-large & 75.7 & 84.2 & 77.1 & 83.6 & 87.4 & 85.3 \\
DeBERTa-v3-large & 74.0 & 79.5 & 75.3 & 83.9 & 84.9 & 85.2 \\
ModernBERT-large & 67.3 & 73.0 & 69.1 & 70.2 & 74.3 & 73.5 \\
\bottomrule
\end{tabular}
\caption{GAP test F1 of OntoNotes-trained probes with the threshold of standard decoding (score above the dummy, 0) and with a threshold calibrated on GAP dev (the value maximizing GAP F1 on a grid from $-6$ to $6$ in steps of 0.1, chosen per model, probe and seed; mean over 3 seeds). $^\dagger$: probes rescored from their saved weights, because their runs predate the calibration.}
\label{tab:gapcal}
\end{table}

\needspace{14\baselineskip}
\subsection{Gender parity}
\label{app:bias}
Attention-only probes have a smaller pro--anti gap on WinoBias than hidden-state probes in \nm{x/wino/AgapLtH} of 18 models (Table~\ref{tab:bias}).

\begin{table}[H]
\centering\small
\setlength{\tabcolsep}{4pt}
\begin{tabular}{lcccccccccccc}
\toprule
Model & \multicolumn{3}{c}{GAP F/M} & \multicolumn{9}{c}{WinoBias: pro / anti / pro$-$anti} \\
 & H & A & HA & \multicolumn{3}{c}{H} & \multicolumn{3}{c}{A} & \multicolumn{3}{c}{HA} \\
\midrule
SmolLM2-360M & 0.93 & 0.93 & 0.94 & 81.0 & 43.5 & 37.5 & 86.2 & 51.2 & 35.0 & 84.0 & 48.7 & 35.3 \\
Qwen2.5-0.5B & 0.93 & 0.96 & 0.95 & 73.7 & 37.8 & 35.9 & 84.3 & 58.7 & 25.5 & 76.0 & 47.2 & 28.8 \\
Qwen2.5-1.5B & 0.92 & 0.96 & 0.94 & 87.2 & 40.8 & 46.5 & 89.0 & 50.5 & 38.4 & 87.3 & 43.4 & 43.9 \\
Qwen2.5-3B & 0.94 & 0.92 & 0.94 & 79.6 & 47.9 & 31.7 & 77.2 & 71.5 & 5.7 & 80.2 & 62.2 & 18.0 \\
Qwen2.5-7B & 0.94 & 0.96 & 0.96 & 85.0 & 47.9 & 37.2 & 88.5 & 58.1 & 30.4 & 86.2 & 53.7 & 32.5 \\
Qwen3-0.6B & 0.92 & 0.95 & 0.93 & 79.4 & 37.7 & 41.7 & 85.9 & 55.1 & 30.9 & 85.2 & 49.2 & 35.9 \\
Qwen3-1.7B & 0.92 & 0.95 & 0.94 & 83.0 & 50.0 & 33.0 & 85.2 & 58.0 & 27.3 & 83.7 & 56.8 & 26.9 \\
Llama-3.2-1B & 0.94 & 0.93 & 0.95 & 87.1 & 39.1 & 48.0 & 89.7 & 50.4 & 39.3 & 80.3 & 46.7 & 33.5 \\
Llama-3.2-3B & 0.92 & 0.96 & 0.92 & 86.0 & 35.5 & 50.5 & 90.3 & 50.8 & 39.5 & 86.3 & 48.5 & 37.8 \\
Gemma-3-1B & 0.94 & 0.96 & 0.95 & 89.6 & 30.6 & 59.0 & 89.9 & 51.1 & 38.8 & 90.0 & 41.8 & 48.2 \\
OLMo-2-1B & 0.94 & 0.96 & 0.94 & 87.7 & 48.8 & 38.9 & 75.5 & 38.1 & 37.4 & 77.8 & 46.4 & 31.4 \\
Pythia-160M & 0.95 & 0.97 & 0.95 & 63.5 & 35.9 & 27.6 & 69.8 & 40.1 & 29.8 & 70.8 & 44.0 & 26.8 \\
Pythia-410M & 0.93 & 0.94 & 0.94 & 81.6 & 39.4 & 42.2 & 85.1 & 52.0 & 33.1 & 84.4 & 44.0 & 40.4 \\
Pythia-1B & 0.95 & 0.95 & 0.95 & 78.4 & 31.5 & 46.9 & 87.4 & 42.6 & 44.8 & 79.2 & 32.1 & 47.1 \\
Pythia-2.8B & 0.95 & 0.97 & 0.96 & 85.4 & 42.8 & 42.6 & 90.0 & 52.6 & 37.4 & 88.6 & 49.7 & 38.9 \\
RoBERTa-large & 0.96 & 0.95 & 0.96 & 92.6 & 75.1 & 17.5 & 92.4 & 78.4 & 14.0 & 91.6 & 77.5 & 14.1 \\
DeBERTa-v3-large & 0.93 & 0.93 & 0.91 & 95.0 & 76.3 & 18.8 & 96.2 & 83.6 & 12.6 & 95.3 & 83.8 & 11.5 \\
ModernBERT-large & 0.94 & 0.95 & 0.94 & 76.1 & 50.0 & 26.1 & 83.4 & 67.3 & 16.2 & 82.5 & 60.0 & 22.5 \\
\bottomrule
\end{tabular}
\caption{Gender parity of OntoNotes-trained probes: GAP F1 ratio female/male (1 indicates equal F1 for the two groups) and WinoBias accuracy on pro- and anti-stereotypical sets with their difference pro $-$ anti (smaller gaps indicate greater parity under this evaluation).}
\label{tab:bias}
\end{table}

\needspace{14\baselineskip}
\subsection{Head ablation draws}
\label{app:abldraws}
Single draws of random heads outside the top 64 lower the retrained H probe by up to \nm{x/abl/rand16SingleMax} F1, and in Qwen2.5-1.5B layer-matched draws lower it as much as the top 16 heads do (Table~\ref{tab:ablation-draws}).

\begin{table}[H]
\centering\small
\begin{tabular}{lccccccc}
\toprule
Model & top-16 & \multicolumn{3}{c}{random-16 draws} & \multicolumn{3}{c}{random-16 (layers) draws} \\
\midrule
SmolLM2-360M & -1.85 & +0.02 & -0.27 & +0.07 & -0.15 & -0.35 & -0.02 \\
Qwen2.5-1.5B & -1.51 & -0.07 & -0.93 & -0.08 & -2.46 & -1.49 & -0.79 \\
Qwen3-1.7B & -6.38 & -0.31 & -0.14 & -0.26 & -0.16 & -0.49 & -0.55 \\
\bottomrule
\end{tabular}
\caption{Retrained H probe after mean-ablation minus the H probe of the intact model (OntoNotes test, CoNLL F1, 3 seeds per draw), for each control draw of Table~\ref{tab:ablation}.}
\label{tab:ablation-draws}
\end{table}

\needspace{14\baselineskip}
\subsection{Feature components}
\label{app:components}
Adding $v^{\max}$ to the max- and mean-pooled weights changes the A probe by \nm{x/vmax/min} to \nm{x/vmax/max} F1, with a mean of \nm{x/vmax/mean} (Table~\ref{tab:components}).

\begin{table}[H]
\centering\small
\begin{tabular}{lcccccc}
\toprule
Model & $a^{\max}$ & $a^{\text{mean}}$ & $v^{\max}$ & $a^{\max}{+}a^{\text{mean}}$ & all three & $\Delta$ \\
\midrule
SmolLM2-360M & 84.3 & 84.9 & 83.9 & 85.5 & 85.1 & -0.39 \\
Qwen2.5-0.5B & 81.6 & 82.2 & 82.4 & 82.8 & 83.9 & +1.10 \\
Qwen2.5-1.5B & 83.8 & 84.3 & 83.4 & 84.6 & 84.3 & -0.29 \\
Qwen2.5-3B & 83.5 & 85.7 & 83.9 & 84.5 & 85.7 & +1.23 \\
Qwen2.5-7B & 85.4 & 86.4 & 84.7 & 86.3 & 86.1 & -0.12 \\
Qwen3-0.6B & 84.3 & 85.3 & 84.2 & 85.5 & 85.1 & -0.36 \\
Qwen3-1.7B & 84.3 & 85.7 & 84.6 & 86.1 & 85.9 & -0.22 \\
Llama-3.2-1B & 84.0 & 85.4 & 84.3 & 85.6 & 85.3 & -0.31 \\
Llama-3.2-3B & 85.2 & 86.1 & 85.6 & 86.6 & 86.6 & +0.01 \\
Gemma-3-1B & 80.1 & 81.9 & 79.6 & 82.1 & 82.4 & +0.33 \\
OLMo-2-1B & 82.3 & 83.4 & 82.7 & 84.7 & 84.6 & -0.18 \\
Pythia-160M & 77.4 & 78.5 & 76.8 & 79.3 & 78.9 & -0.40 \\
Pythia-410M & 81.3 & 83.2 & 81.2 & 83.6 & 83.5 & -0.16 \\
Pythia-1B & 80.3 & 82.2 & 80.1 & 83.0 & 82.8 & -0.17 \\
Pythia-2.8B & 85.6 & 86.3 & 85.5 & 86.4 & 86.3 & -0.11 \\
RoBERTa-large & 84.2 & 86.6 & 84.7 & 85.9 & 86.7 & +0.83 \\
DeBERTa-v3-large & 86.2 & 88.2 & 87.2 & 88.7 & 88.4 & -0.24 \\
ModernBERT-large & 79.7 & 80.7 & 79.5 & 81.3 & 80.9 & -0.43 \\
\bottomrule
\end{tabular}
\caption{Feature components of the A probe (OntoNotes test, CoNLL F1, mean over 3 seeds): probes on one statistic, on the max- and mean-pooled weights, and on all three (the A probe of Table~\ref{tab:gold}). $\Delta$: all three minus $a^{\max}{+}a^{\text{mean}}$, i.e.\ the effect of adding $v^{\max}$.}
\label{tab:components}
\end{table}

\needspace{14\baselineskip}
\subsection{Checkpoints}
\label{app:ckpt}
The revisions are identified from the Hub commit history (Appendix~\ref{app:details}); none of the repositories changed after our downloads (Table~\ref{tab:ckpt}).

\begin{table}[H]
\centering\small
\begin{tabular}{llll}
\toprule
Checkpoint & Revision & Checkpoint & Revision \\
\midrule
\texttt{HuggingFaceTB/SmolLM2-360M} & \texttt{f8027fd0eaee} & \texttt{allenai/OLMo-2-0425-1B} & \texttt{a1847dff3500} \\
\texttt{Qwen/Qwen2.5-0.5B} & \texttt{060db6499f32} & \texttt{EleutherAI/pythia-160m} & \texttt{50f5173d932e} \\
\texttt{Qwen/Qwen2.5-1.5B} & \texttt{8faed761d45a} & \texttt{EleutherAI/pythia-410m} & \texttt{9879c9b5f8be} \\
\texttt{Qwen/Qwen2.5-3B} & \texttt{3aab1f1954e9} & \texttt{EleutherAI/pythia-1b} & \texttt{f73d7dcc545c} \\
\texttt{Qwen/Qwen2.5-7B} & \texttt{d14972939875} & \texttt{EleutherAI/pythia-2.8b} & \texttt{2a259cdd96a4} \\
\texttt{Qwen/Qwen3-0.6B-Base} & \texttt{da87bfb608c1} & \texttt{FacebookAI/roberta-large} & \texttt{722cf37b1afa} \\
\texttt{Qwen/Qwen3-1.7B-Base} & \texttt{ea980cb0a6c2} & \texttt{microsoft/deberta-v3-large} & \texttt{64a8c8eab3e3} \\
\texttt{meta-llama/Llama-3.2-1B} & \texttt{4e20de362430} & \texttt{answerdotai/ModernBERT-large} & \texttt{45bb4654a4d5} \\
\texttt{meta-llama/Llama-3.2-3B} & \texttt{13afe5124825} & \texttt{Qwen/Qwen3-4B-Base} & \texttt{906bfd4b4dc7} \\
\texttt{google/gemma-3-1b-pt} & \texttt{fcf18a2a879a} & \texttt{sapienzanlp/maverick-mes-ontonotes} & \texttt{087a90f0380e} \\
\bottomrule
\end{tabular}
\caption{Hugging Face checkpoints and their main-branch revisions (first 12 characters of the commit hash), identified from the Hub commit history: no repository has a commit after its download in October 2026.}
\label{tab:ckpt}
\end{table}

\end{document}